\documentclass[10pt]{article} % For LaTeX2e
\usepackage[preprint]{tmlr}

\usepackage{amsmath,amsfonts,bm}

\def\eqref#1{equation~\ref{#1}}
\def\1{\bm{1}}

\DeclareMathAlphabet{\mathsfit}{\encodingdefault}{\sfdefault}{m}{sl}
\SetMathAlphabet{\mathsfit}{bold}{\encodingdefault}{\sfdefault}{bx}{n}

\usepackage{hyperref}
\usepackage{url}
\usepackage{amsmath}
\usepackage{amssymb}
\usepackage{subcaption}
\usepackage{multirow}
\usepackage{graphicx}
\usepackage{booktabs}

\title{PI-SAE: Aligning Sparse Autoencoders with Shape-Part Concepts for 3D Multimodal Foundation Models}

\author{\name Jie Ma \email jie.ma@wayne.edu \\
      \addr Department of Computer Science\\
      Wayne State University
      \AND
      \name Yi Zhu \email yzhu39@wayne.edu \\
      \addr Department of Computer Science\\
      Wayne State University
}

\def\month{MM}  % Insert correct month for camera-ready version
\def\year{YYYY} % Insert correct year for camera-ready version
\def\openreview{\url{https://openreview.net/forum?id=XXXX}} % Insert correct link to OpenReview for camera-ready version

\begin{document}

\maketitle

\begin{abstract}
Pretrained 3D multimodal foundation models learn rich point-cloud representations, yet their internal representations remain largely opaque. Sparse autoencoders (SAEs) offer a promising approach to concept-level interpretation by decomposing dense representations into sparse latent directions. Although SAEs have been studied in language and 2D vision foundation models, their application to 3D multimodal foundation models remains largely unexplored. For 3D multimodal models, shape-part concepts such as chair back and lamp shade provide a natural basis for interpretation. However, conventional SAEs are discovery-oriented and provide no mechanism for ensuring that predefined shape-part concepts are represented in the SAE latent. In this paper, we introduce the Part-Intervention Sparse Autoencoder (PI-SAE), an intervention-based training framework that encourages SAE to encode a predefined set of shape-part concepts. The core idea of PI-SAE is to remove a target part from a point cloud and encourage the resulting activation change to be captured by a small subset of latent directions, thereby encouraging those directions to encode the corresponding part concept. Experiments show that PI-SAE learns more class-specific latent directions than a conventional reconstruction-only SAE. Human audits further demonstrate that PI-SAE successfully captures the target part concepts, while part-removal experiments provide causal evidence for this alignment. Finally, we show that PI-SAE can be used as a concept bottleneck for interpretable point-cloud classification.
\end{abstract}

\section{Introduction}

Pretrained 3D multimodal foundation models have been widely used for point-cloud understanding, supporting tasks such as classification, retrieval, and cross-modal alignment~\cite{guo2023point,xue2023ulip,liu2023openshape,zhou2024uni3d}. These models encode a point cloud into a sequence of token representations containing rich geometric and semantic information. However, their internal representations remain largely opaque. Existing interpretability methods for point-cloud models primarily identify the input points or regions that influence a particular prediction. Although such explanations reveal where a model obtains its evidence, they do not reveal what semantic concepts are encoded in its internal representation.

Sparse autoencoders (SAEs) offer a promising approach to concept-level interpretation. An SAE decomposes dense neural representations into an overcomplete and sparse latent representation. Recent studies in language and 2D vision foundation models~\cite{bricken2023towards,cunningham2023sparse,gao2025scaling,lim2025sparse,stevens2025interpretable} have proved that the learned SAE latent directions can encode human-interpretable concepts. However, the use of SAEs for interpreting 3D multimodal foundation models remains largely unexplored.

For 3D multimodal models that take point clouds as input, shape-part concepts such as chair back and lamp shade, provide a natural basis for interpreting learned representations because they correspond to spatially localized geometric components of a 3D object. An SAE that reliably represents predefined part concepts can reveal whether and where those concepts are encoded and support interpretable downstream tasks such as classification, especially when the interpretation or prediction requires a known concept vocabulary. However, conventional reconstruction-only SAE is inherently discovery-oriented, providing no mechanism for ensuring that a predefined part concept is represented in its latent space. 

%However, a reconstruction-only SAE is inherently discovery-oriented rather than concept-controllable. Its latent space is optimized to reconstruct the input representations under a sparsity constraint, but there is no mechanism ensuring that a target concept will be represented by a certain latent direction. Consequently, a target concept of a point cloud shape part such as a chair back or lamp shade may not be encoded in any latent directions. This limitation is particularly important when the learned latent directions are intended to support concept-based inspection, intervention, or downstream decision making, in which certain concepts of point cloud shape part are required.

This raises the central question of our work: \emph{Can we train an SAE for a 3D foundation model such that its latent directions represent a predefined set of shape-part concepts?} 

Our key intuition is that removing a semantic part from a point cloud provides a controlled signal for identifying the SAE latent directions that represent the removed part. If an SAE latent direction encodes the concept of the removed part, its activation should change substantially after the intervention, while directions encoding unrelated content should remain relatively stable.

\begin{figure}[t]
  \centering
  \includegraphics[width=0.8\linewidth]{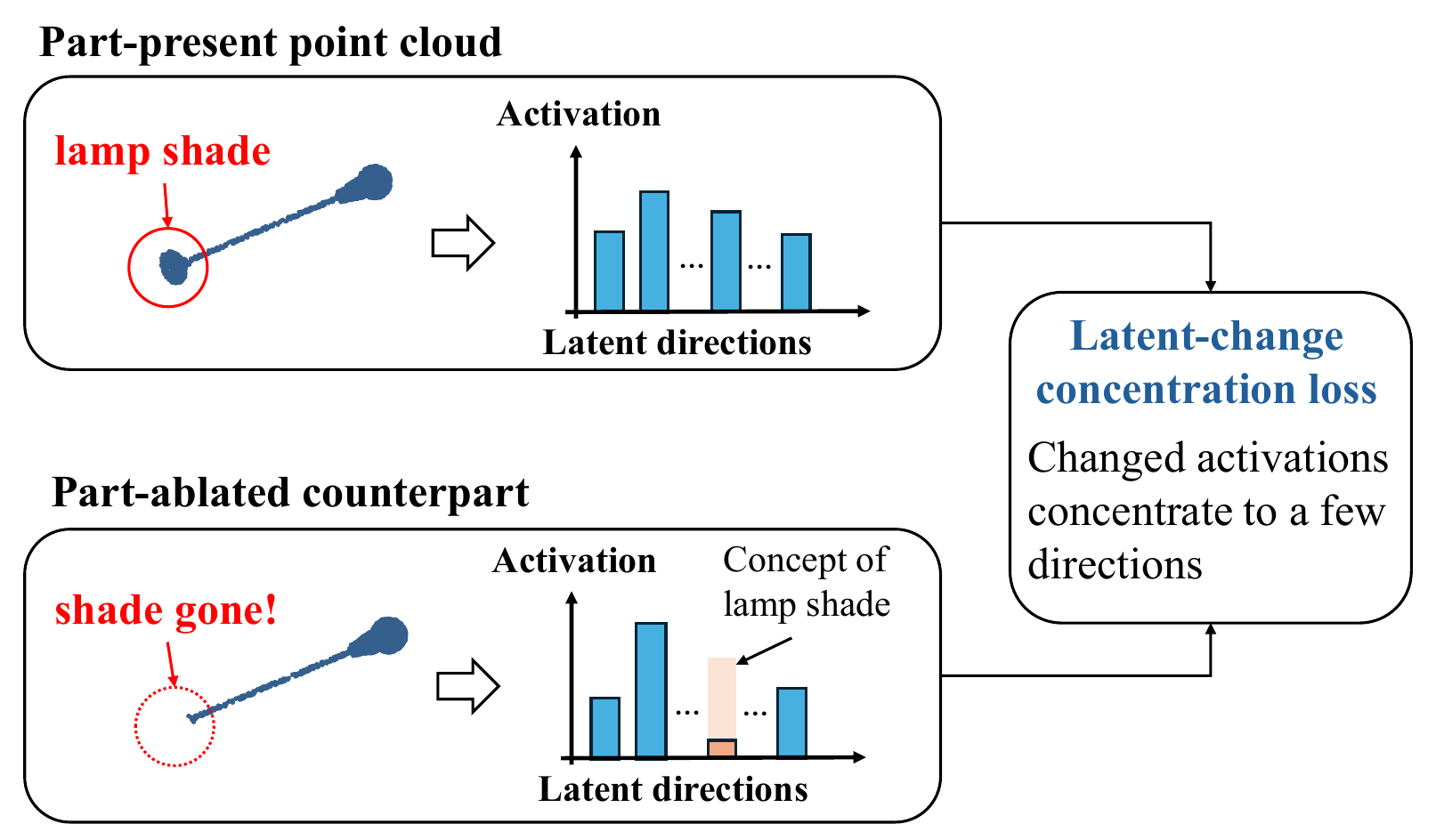}
  \caption{An example of the training objective. By encouraging the activation changes induced by part intervention to concentrate in a few latent directions, the SAE learns to encode the corresponding part concept into these directions.}
  \label{fig:idea}
\end{figure}

Based on this intuition, we introduce the \emph{Part-Intervention Sparse Autoencoder} (PI-SAE), an intervention-based SAE training framework. Figure~\ref{fig:idea} shows an illustrative example. PI-SAE first constructs part-intervention pairs, each consisting of a part-present point cloud and a part-ablated counterpart obtained by removing a target part. It then applies a latent-change concentration loss that encourages the activation change induced by part removal to be captured by a small subset of SAE latent directions. This objective encourages those latent directions to encode the corresponding target part concept.

Our evaluations show that the resulting PI-SAE learns latent directions that represent more class-specific concepts than those learned by a conventional reconstruction-only SAE. Human audits further demonstrate that PI-SAE successfully aligns target part concepts with SAE latent directions. We also perform part-removal interventions to obtain causal evidence for this alignment: removing a target part selectively suppresses the directions associated with that part. Finally, we organize the learned latent directions into an SAE-encoded concept layer and demonstrate its utility as a concept bottleneck for interpretable point-cloud classification.

\paragraph{Contributions.}
\begin{itemize}
\item To the best of our knowledge, we are the first to study SAE for point-cloud representations in 3D multimodal foundation models, with the goal of aligning learned SAE latent directions with target part concepts.

\item We introduce PI-SAE, an intervention-based training framework that constructs part-intervention pairs and uses a latent-change concentration loss to encourage SAE latent directions to encode target part concepts.

\item We evaluate the effectiveness of PI-SAE through quantitative analysis, human concept audits, and part-removal interventions. We also demonstrate that PI-SAE can be used as a concept bottleneck for interpretable point-cloud classification.

\end{itemize}

\section{Related Work}

\paragraph{3D multimodal foundation models.}
Recent advances have shifted from task-specific point-cloud models toward 3D multimodal foundation models that learn transferable representations with supervision from images or language. These models typically use a 3D encoder to map an input point cloud to a set of point-cloud features, often represented as local tokens. The encoder is trained to align these features with a text embedding space or a broader multimodal embedding space~\cite{xue2023ulip,guo2023point,liu2023openshape,zhou2024uni3d}. The resulting encoder, or a similarly pretrained 3D encoder, can then be connected to a large language model for point–language understanding and generation~\cite{xu2024pointllm,qi2024gpt4point,qi2024shapellm}.

%These representations can be aligned with an image-text or broader multimodal embedding space, as in ULIP, Point-Bind, OpenShape, and Uni3D~\cite{xue2023ulip,guo2023point,liu2023openshape,zhou2024uni3d}, or connected to an LLM for point-language interaction, as in PointLLM, GPT4Point, and ShapeLLM~\cite{xu2024pointllm,qi2024gpt4point,qi2024shapellm}.  
%The MAE paradigm of \citet{he2021maskedautoencodersscalablevision} has been adapted to 3D point clouds by\citet{yu2022pointbertpretraining3dpoint,pang2022maskedautoencoderspointcloud, zhang2022pointm2aemultiscalemaskedautoencoders}, with \citet{zhang2022learning3drepresentations2d} additionally distilling 2D pretrained knowledge into the 3D encoder through image-guided masking and 2D-semantic reconstruction; this is the encoder our SAE operates on. A parallel line of work aligns point clouds with text and image modalities through contrastive pretraining \citep{xue2023uliplearningunifiedrepresentation, guo2023pointbindpointllmaligning, liu2023openshapescaling3dshape, zhou2023uni3dexploringunified3d}; we use Point-Bind \citep{guo2023pointbindpointllmaligning} as our multimodal baseline in Section~\ref{sec:cbm}. The rapid growth of these foundation models motivates the need for interpretability tools that operate on their internal representations.

\paragraph{Interpretability for 3D point cloud models.}
Existing interpretability methods for 3D point cloud models can be broadly grouped into prototype-based and attribution-based approaches. Prototype-based methods provide global or case-based explanations. Some methods synthesize point clouds that strongly activate a class or model unit~\cite{tan2023visualizing,tan2024dam}, while others explain predictions through learned object prototypes or class sub-centers~\cite{arnold2022improved,feng2024interpretable3d}. Attribution-based approaches assign importance to input points using gradients, perturbations, or local surrogate models~\cite{zheng2019pointcloud,tan2022surrogate,tayyub2022explaining,schinagl2022occam}. These methods have been applied to classification models such as PointNet, PointNet++, and DGCNN, as well as scene-level detectors such as VoteNet~\cite{qi2017pointnet,qi2017pointnet++,wang2019dynamic,qi2019deep}.
Although these methods reveal \emph{where} predictive evidence is located, they do not provide concept-level explanations that reveal which human-interpretable concepts are encoded in the learned representations. In contrast, our work applies SAEs to point-cloud representations to reveal such concepts.

%and \citet{} extend activation maximization to point clouds for global explanations. \citet{Romanelis_2024} visualize the attention patterns of self-supervised point cloud transformers but do not decompose the representation into named features. \citet{feng2024interpretable3d} replace the standard classification head with a prototype-based classifier, and \citet{li2025infoconsidentifyinginterpretablecritical} identify critical input points via an information-theoretic criterion.

\paragraph{Sparse Autoencoders.}
Sparse Autoencoders (SAEs) have recently emerged as an effective tool for mechanistic interpretability, decomposing dense neural network representations into sparse latent features that correspond to human-understandable concepts. This approach is motivated by the superposition hypothesis~\citet{elhage2022toy}, which states that networks encode more independent features than they have neurons by representing them as non-orthogonal linear combinations. SAEs aim to recover these underlying features from the resulting superposed representations. They have been widely studied both in large language models (LLMs) and vision-language models (VLMs). In LLMs, SAEs have been used to recover relatively monosemantic features from model activations and have since been scaled to larger models with improved Top-$k$ and gated formulations~\cite{bricken2023towards,cunningham2023sparse,templeton2026scaling,gao2025scaling,rajamanoharan2024improving}. In vision and vision-language models, SAEs have been used to extract localized or hierarchical concepts~\cite{lim2025sparse,zaigrajew2025interpreting,stevens2025interpretable}. 

However, most existing work focuses on language and 2D vision models. The closest prior application of SAEs to 3D representations is the recent work in~\citet{miao2025features}, which trains an unsupervised SAE for a 3D reconstruction variational autoencoder (VAE) and analyzes the learned features as phase-like discrete states. However, their study focuses on a generative VAE rather than a multimodal foundation model that aligns 3D representations with text embeddings. In contrast, our work applies SAEs to 3D multimodal foundation models and explicitly encourages the learned latent directions to encode target part concepts.

\paragraph{Concept-aligned SAEs.} 
Recent work has explored how to guide SAE latent directions toward predefined concepts using additional supervision for language and 2D models. In language models, \cite{yang2025alignsae} explicitly associates each concepts with a dedicated SAE latent direction through a supervised post-training stage. In vision models, \cite{kulkarni2026interpretable} introduces a separate supervised concept branch alongside the SAE latent representation and encourage the two branches to remain disentangled. 

Our work instead focuses on 3D foundation models and adopts a different form of supervision that is naturally grounded in 3D geometry. Rather than directly assigning concepts to specific latent directions, we construct part-intervention pairs and encourage the resulting changes in SAE latent activations to be captured by a subset of directions. This removes the need to specify in advance which latent index should encode each concept or to introduce a separate concept branch.

%A recent line of work makes SAE dictionaries correspond to a predefined concept inventory by adding explicit concept supervision, but does so in language and 2D vision and at a labelling cost that our 3D setting is able to avoid. \citet{yang2026alignsaeconceptalignedsparseautoencoders} bind each concept of a curated text ontology to a dedicated latent slot through a supervised post-training stage for LLM SAEs, which presupposes both the ontology and a one-slot-per-concept reservation of dictionary capacity. \citet{kulkarni2026interpretablesteerableconceptbottleneck} attach a separately supervised concept branch to a vision SAE, kept disentangled from the unsupervised features by an orthogonality penalty. Both approaches depend on per-concept supervision and on reserving capacity for named concepts in advance. Our objective requires none of these: it consumes no text ontology, reserves no latent slots, and uses no per-latent concept labels, drawing its entire signal from part segmentations already present in ShapeNetPart by contrasting a shape with a variant in which one physical part has been removed (Section~\ref{sec:method_loss}). The same supervision is therefore available in any part-annotated 3D dataset.

\section{Methods}
\label{sec:method}

\subsection{SAE Architecture}
\label{sec:method_sae}
We first present the SAE architecture for 3D multimodal foundation models. Given an input point cloud $\mathbf{X}$, we denote the token representations extracted by the 3D encoder as: $(\mathbf{z}_1,\dots,\mathbf{z}_T), \mathbf{z}_t\in \mathbb{R}^D$ for $t=1,\dots,T$, where $T$ is the number of tokens and $D$ is the token dimension. Following the settings in~\cite{lim2024sparse}, we apply the same SAEs to each token representation produced by the 3D encoder. 

\textbf{SAE encoder.} The SAE consists of an encoder and an decoder. The encoder maps each token representation $\mathbf{z}_t$ into a high dimensional latent space:
\begin{equation}
\tilde{\mathbf{h}}_t = \phi(W_E^\intercal \mathbf{z}_t + \mathbf{b}_E),
\label{eq:encoder}
\end{equation}
where $W_E \in \mathbb{R}^{D\times M}$ and $\mathbf{b}_E \in \mathbb{R}^{M}$ are the encoder weights and bias, respectively; $M$ denotes the dimension of SAE latent space. $\phi(\cdot)$ denotes the ReLU activation. We set $M = 4{,}096$, making the SAE latent dimension more than an order of magnitude larger than the input token dimension. Following~\cite{lim2024sparse}, we refer to the column vectors of the encoder as \textit{SAE latent directions}. The encoder therefore encodes $M$ SAE latent directions, each of which may represent a candidate concept. We refer to $\tilde{\mathbf{h}}_t$ as the vector of \textit{SAE latent activations}, where its $m$-th element quantifies the activation of the $m$-th latent direction (its associated candidate concept) for token $t$.

\textbf{Top-$k$ masking.} To obtain a strictly sparse latent space, we adopt the top-$k$ masking, following~\citet{gao2025scaling}. Specifically, only the $k$ largest entries of $\tilde{\mathbf{h}}$ are retained, and all other entries are set to zero:
\begin{equation}
\mathbf{h}_t = \mathcal{M}_{k}(\tilde{\mathbf{h}}_t;,k) = \mathcal{M}_{k}\bigl(\phi(W_E^\intercal \mathbf{z}_t + \mathbf{b}_E);,k\bigr).
\end{equation}
We set $k=32$, corresponding to an activation rate of $k/M<1\%$ for each token. 

\textbf{SAE decoder.} The decoder reconstructs the original token representation from the SAE latent activations:
\begin{equation}
\widehat{\mathbf{z}}_t=g(\mathbf{h}_t)=\mathbf{W}_D^\top\mathbf{h}_t+\mathbf{b}_D,
\label{eq:decoder}
\end{equation}
where $W_D \in \mathbb{R}^{M\times D}$ and $\mathbf{b}_D \in \mathbb{R}^{D}$ are the decoder weights and bias, respectively. 

The complete SAE mapping for each token is
\begin{equation}
\mathrm{SAE}(\mathbf{z}_t)
=
W_D^\intercal
\mathcal{M}_{k}\bigl(\phi(W_E^\intercal \mathbf{z}_t + \mathbf{b}_E);,k\bigr)
+ \mathbf{b}_D.
\end{equation}

\subsection{Sample-level Latent Activation}
\label{sec:method_profile}
For each token embeddings produced by 3D encoder, the SAE generates token-level SAE latent activations, which measures how strongly each SAE latent direction responds to an individual token. To characterize the activations of SAE latent directions over an entire point cloud, we aggregate the token-level activations into sample-level SAE latent activations. 

For each latent direction $m$, we select the $L$ tokens with the highest activation values and average those values:
\begin{equation}
s_m(\mathbf{X})=\frac{1}{L}\sum_{t\in\mathcal{T}^{(m)}_L(\mathbf{X})}\tilde{h}_{t,m},
\label{eq:sample_profile}
\end{equation}
where $\tilde{h}_{t,m}$ is the activation of direction $m$ before top-$k$ masking for token $t$. $\mathcal{T}^{(m)}_L(\mathbf{X})$ indexes the $L$ tokens with the largest $\tilde{h}_{t,m}$. In this paper, we set $L=4$ empirically. Repeating this procedure for all $M$ latent directions produces a sample-level profile $\mathbf{s}(\mathbf{X})=[s_m(\mathbf{X})]_{m=1}^M \in \mathbb{R}^{M}$, which is an $M$-dimensional vector describing the overall latent activations of the point cloud $\mathbf{X}$.

\subsection{Training with Shape Part Intervention}
\label{sec:training}
Our goal is to make certain SAE latent directions represent the target part concepts. To achieve this, we propose a training framework based on the shape part intervention. Figure~\ref{fig:idea} shows an illustrative example. We first construct part-intervention point cloud pairs consisting of a part-present point cloud $\mathbf{X}^{+p}$ and a part-ablated counterpart $\mathbf{X}^{-p}$. We then train the SAE to encourage the difference between their sample-level SAE latent activations to be concentrated in a small number of latent directions. In this way, we can force these SAE latent directions to represent the corresponding part concepts. 

\paragraph{Part-Intervention pairs.}
Given a point cloud sample $\mathbf{X}^{+p}$ containing the target part $p$, we remove all points associated with $p$ to create a part-ablated counterpart $\mathbf{X}^{-p}$. The resulting a part-intervention pair
$(\mathbf{X}^{+p},\mathbf{X}^{-p})$ differs primarily in the presence of the target part. We create a part-intervention pair for each point cloud sample and each target part in a predefined set, resulting a part-intervention dataset.

\paragraph{Latent-change concentration loss.}
We then introduce a latent-change concentration loss that encourages the difference between the sample-level SAE latent activations of a part-intervention pair to be concentrated in a small number of latent directions.

Given the a part-intervention pair
$(\mathbf{X}^{+p},\mathbf{X}^{-p})$, we first normalize each sample-level latent activation vector by its $\ell_1$-norm and compute their element-wise absolute difference: 
\begin{equation}
    \boldsymbol{\delta}=\left| \frac{\mathbf{s}(\mathbf{X}^{+p})}{\lVert\mathbf{s}(\mathbf{X}^{+p})\rVert_1} - \frac{\mathbf{s}(\mathbf{X}^{-p})}{\lVert\mathbf{s}(\mathbf{X}^{-p})\rVert_1}\right|.
\end{equation}
We then normalize $\boldsymbol{\delta}$ to obtain a probability distribution over the $M$ latent directions: $\mathbf{q}=\boldsymbol{\delta}/\lVert\boldsymbol{\delta}\rVert_1 \in \mathbb{R}^M$. 

We measure the concentration of the latent-activation change using normalized Shannon entropy. A low entropy indicates that the change is concentrated in a small number of latent directions, whereas a high entropy indicates that it is distributed broadly across the latent space. Accordingly, we define the latent-change concentration loss as:
\begin{equation}
\begin{aligned}
\mathcal{L}_{\Delta}(\mathbf{X}^{+p},\mathbf{X}^{-p})=w_{\Delta} H(\mathbf{q}), \\
H(\mathbf{q})=-\frac{1}{\log M}\sum_{m=1}^{M} q_m \log q_m
\end{aligned}
\label{eq:pairwise-concentration}
\end{equation}
where $w_{\Delta}=\frac{1}{2}\lVert\boldsymbol{\delta}\rVert_1$ measures the overall magnitude of the latent activation difference, which aims to down-weight pairs that differ weakly. We stop gradients through $w_{\Delta}$, treating it as a constant during backpropagation while retaining gradients through $H(\mathbf{q})$. This prevents the model from trivially reducing the loss by decreasing $w_{\Delta}$ rather than concentrating $H(\mathbf{q})$.

\paragraph{Reconstruction loss.}
To retain the standard SAE objective, we define the token-level reconstruction loss as:
\begin{equation}
\ell(\mathbf{z}_t)=\left|\mathrm{SAE}(\mathbf{z}_t) - \mathbf{z}_t\right|_2^2+\lambda_1\left|\mathbf{h}_t\right|_1,
\label{eq:rec}
\end{equation}
where the first term encourages faithful reconstruction of the input token representation, and the second term penalizes the magnitude of the nonzero latent activations. %Because top-$k$ masking already fixes the maximum number of active latent directions, the $\ell_1$ term regularizes activation magnitude rather than the number of active directions.

For a part-intervention pair
$(\mathbf{X}^{+p},\mathbf{X}^{-p})$, let $\{\mathbf{z}^{+p}_t\}_{t=1}^{T^{+}}$ and $\{\mathbf{z}^{-p}_t\}_{t=1}^{T^{-}}$ denote their token representations, respectively. The reconstruction loss for the pair is:
\begin{equation}
\begin{aligned}
\mathcal{L}_{\mathrm{rec}}
\left(\mathbf{X}^{+p},\mathbf{X}^{-p}\right) = \frac{1}{2T} \sum_{t=1}^{T} \Bigg( \ell(\mathbf{z}^{+p}_t)+\ell(\mathbf{z}^{-p}_t) \Bigg).
\end{aligned}
\label{eq:pair-reconstruction}
\end{equation}

\paragraph{Overall objective.}
The final training objective combines the latent-change concentration loss and reconstruction loss. Let $\mathcal{D}_{\mathrm{PI}}$ denote the distribution of part-intervention pairs. We optimize
\begin{equation}
\begin{aligned}
\mathcal{J}(\theta)=\mathbb{E}_{(\mathbf{X}^{+p},\mathbf{X}^{-p})\sim\mathcal{D}_{\mathrm{PI}}}\Big[&\mathcal{L}_{\mathrm{rec}}+
\lambda_{\Delta}\mathcal{L}_{\Delta}\Big],
\end{aligned}
\label{eq:overall-objective}
\end{equation}
where $\lambda_{\Delta}$ is a hyperparameter that controls the trade-off between the two loss functions.

\section{Experiments}

\subsection{Experimental setup}

\paragraph{Dataset.}
\label{sec:dataset_setup}
We build the part-intervention dataset using ShapeNetPart~\citep{yi2016scalable}, which
provides object parts annotations on a subset of ShapeNetCore~\cite{chang2015shapenet}. We select $14$ classes and $20$ target parts. Table~\ref{tab:concepts} summarizes the selected classes and corresponding parts. The dataset is split into $28{,}165$ training samples and $2{,}746$ testing samples.

\begin{table}[t]
\centering
\caption{Selected classes and corresponding target parts from ShapeNetPart.}
\begin{tabular}{l l | l l}
\toprule
Class & Target Parts & Class & Target Parts \\
\cline{1-4}
Airplane & wing   & Knife      & handle \\
\cline{3-4}
         & engine & Lamp       & shade  \\
\cline{1-2}\cline{3-4}
Bag      & handle & Motorbike  & tank   \\
\cline{1-2}
Cap      & brim   &            & seat   \\
\cline{1-2}
Car      & wheels &            & handle \\
\cline{1-2}\cline{3-4}
Chair    & back   & Mug        & handle \\
\cline{3-4}
         & leg    & Rocket     & tail   \\
\cline{1-2}
Earphone & cord   &            & nose   \\
\cline{3-4}
         & earcup & Skateboard & wheels \\
\cline{1-2}\cline{3-4}
Guitar   & head   & Table      & leg    \\
\cline{1-4}
\end{tabular}
\label{tab:concepts}
\end{table}

\paragraph{3D multimodal foundation models.} The proposed SAE can be applied to any 3D model that produces token representations. In this paper, we evaluate Point-Bind~\cite{guo2023point}, ULIP~\cite{xue2023ulip} with a PointNeXt backbone~\cite{qian2022pointnext}, and ShapeLLM which uses ReCon++ as its backbone~\cite{qi2024shapellm}.

\paragraph{Training setup.}
All training and evaluations are conducted on two NVIDIA A6000 GPUs, each with 48 GB of memory. We train the SAE for 12 epochs using the AdamW optimizer. During the first 2 epochs, we optimize only the reconstruction objective as a warm-up. We empirically use a learning rate of $2\!\times\!10^{-4}$, a batch size of $16$ pairs, and set $\lambda_1\!=\!10^{-4}$ and $\lambda_{\Delta}\!=\!10^{-2}$. 

\paragraph{Baselines.}
We compare our proposed PI-SAE against two baselines. The first baseline, denoted as \emph{Standard SAE}, uses the same architecture and token embeddings as our method but is trained on the original ShapeNetPart dataset with only the standard reconstruction loss in Eq.~\eqref{eq:rec}. The second baseline, denoted as \emph{Dataset-only}, is trained on the same part-intervention dataset as our PI-SAE but excludes the proposed latent-change concentration loss. Comparing the Dataset-only with our PI-SAE isolates the contribution of the latent-change concentration loss.

\paragraph{Evaluation metrics.}
\label{sec:metrics}
We consider the following evaluation metrics.
\begin{itemize}
\item \textit{Mean Reconstruction Error (MRE).} It measures the mean squared error between each input token $\mathbf{z}_t$ and its reconstruction $\lVert\mathrm{SAE}(\mathbf{z}_t)\!-\!\mathbf{z}_t\rVert_2^{2}$.
\item \textit{Decoder Orthogonality (DO).} It measures the mean absolute pairwise cosine similarity between the $\ell_2$-normalized columns of SAE decoder $W_{\mathrm{dec}}$. A lower value indicates a more disentangled SAE latent direction.

\item \textit{Activation frequency (AF).} A latent direction $m$ is considered \emph{active} for a sample $\mathbf{X}$ when its sample-level activation is larger than a threshold $h_j>\tau_{\mathrm{act}}$, where we set $\tau_{\mathrm{act}} = 0.1$. We define the activation frequency of latent $m$ as the fraction of test samples for which it is active. Latent directions with lower activation frequencies usually represent class-specific concepts. 
\item \textit{Mean Activation value (MAV).} The mean activation value of latent direction $m$ is defined as its average sample-level activation over the test samples for which it is active. Latent directions with higher activation values are more likely to represent meaningful concepts. 
\item \textit{Reference samples.} The reference samples of latent direction $m$ are the point cloud samples that most strongly activate it. Specifically, given the test set, we select the top-$k_{\mathrm{ref}}$ samples ranked by their sample-level activation $s_m(\mathbf{X})$. These reference samples provide a qualitative basis for interpreting the concept represented by a latent direction.
%We set $K=30$ for label entropy and $K\!=\!10$ for qualitative visualization.
\item \textit{Label entropy (LE).} It measures how many unique classes active a latent direction $m$. It is defined as $e_m\!=\!-\sum_c p_{m,c}\log p_{m,c}$, denotes the fraction of the reference samples for latent direction $m$ that belong to class $c$. A lower value of $e_m$ indicates that the latent direction represents a more class-specific concept. 
%\item \textit{Number of inactive latent directions ($N_{inactive}$).} A latent direction is considered \emph{inactive} if its maximum sample-level activation over the entire test set is below $10^{-3}$. We report the total number of inactive latent directions.
\end{itemize}

\subsection{Overall SAE performance}

\begin{table}[t]
\centering
\caption{Quantitative comparison against the baselines.}
\begin{tabular*}{\linewidth}{@{\extracolsep{\fill}} l c c c c c c c c c}
\toprule
Method & MRE\,$\downarrow$ & DO\,$\downarrow$
       & AF & MAV\,$\uparrow$ 
       & LE\,$\downarrow$\\
\midrule
Standard SAE & $0.0841$ & $0.0482$ & $0.214$ & $0.604$ 
         & $0.900$ \\
Dataset-only & $\mathbf{0.0820}$ & 0.0511 & $0.241$ & $0.648$ & $0.852$ \\
\textbf{PI-SAE}     & $0.0927$ & $\mathbf{0.0438}$ & $0.251$ & $\mathbf{0.871}$ 
         & $\mathbf{0.380}$ \\
\bottomrule
\end{tabular*}
\label{tab:main}
\end{table}

\begin{figure*}[t]
  \centering
  \includegraphics[width=\linewidth]{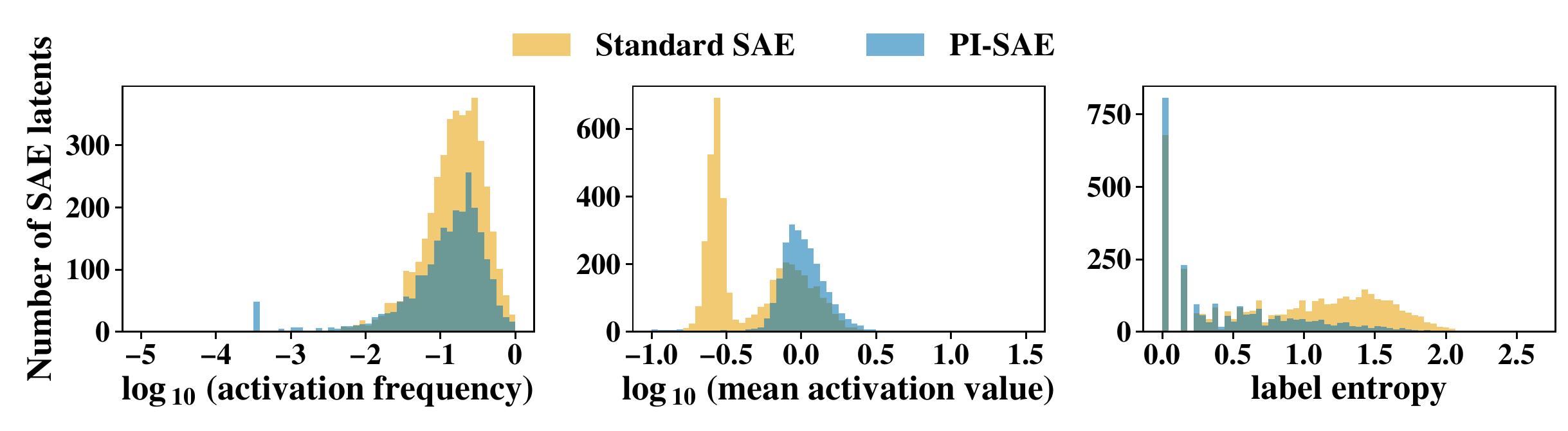}
  \caption{Distribution of latent directions.}
  \label{fig:act_hist}
\end{figure*}

Table~\ref{tab:main} summarizes the quantitative comparison between our proposed PI-SAE and the Standard SAEs, using Point-Bind as the 3D foundation model. Overall, the proposed PI-SAE preserves reconstruction properties of the standard SAE while learning more class-specific latent directions. Specifically, our PI-SAE achieves comparable mean reconstruction error, decoder orthogonality, and activation frequency. We can also find that the learned latent directions in the proposed PI-SAE have higher mean activation values than that in Standard SAE. Moreover, the proposed PI-SAE has substantially smaller mean label entropy of $0.38$, compared with $0.90$ for Standard SAE. Because label entropy measures the class consistency of the reference samples associated with each latent direction, this reduction indicates that the latent directions learned by our proposed PI-SAE are considerably more class-specific and are therefore more likely to capture semantic concepts. 

\paragraph{Distributional analysis.}
Figure~\ref{fig:act_hist} compares the distributions of activation frequency, mean activation value, and label entropy across all latent directions. The activation-frequency distributions of the proposed PI-SAE and the Standard SAE are broadly similar, which aligns with the results in Table~\ref{tab:main}. For mean activation value, Standard SAE exhibits a bimodal distribution, while the proposed PI-SAE has a unimodal distribution shifted toward higher activation values. Moreover, the label-entropy distribution of the proposed PI-SAE is shifted substantially toward zero, indicating that its latent directions are activated by samples from more consistent semantic classes.

\paragraph{Effect of the latent-change concentration loss.}
The comparison between the Dataset-only and the proposed PI-SAE isolates the contribution of the latent-change concentration loss. Training on the part-intervention dataset without this loss only slightly reduces the label entropy relative to the Standard SAE. In contrast, incorporating the latent-change concentration loss results in a substantially larger reduction in label entropy, confirming its effectiveness in promoting more class-consistent latent directions.

\subsection{Visualizations}
\label{sec:res_qual}

\begin{figure*}[t]
  \centering
  \includegraphics[width=\linewidth]{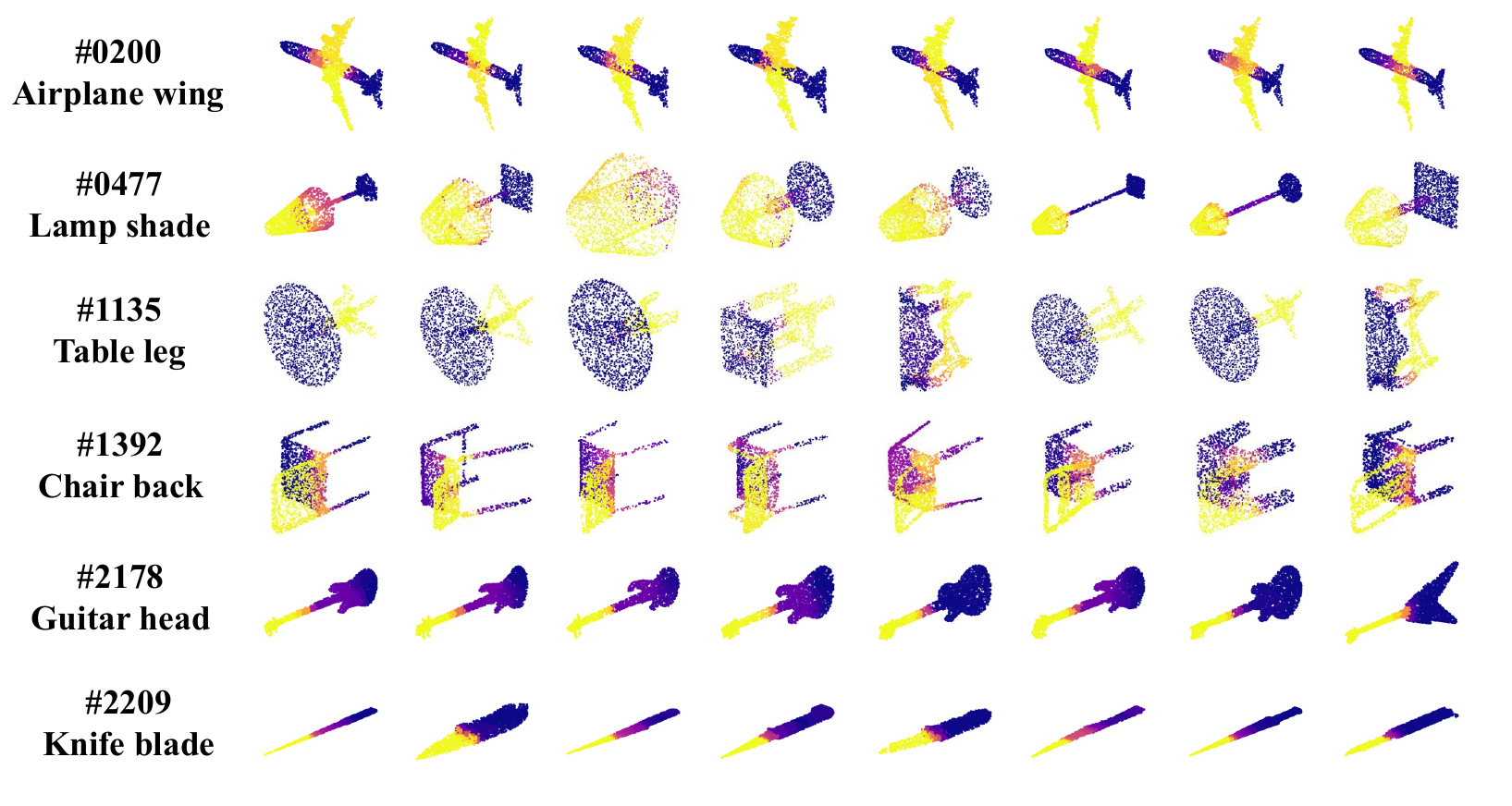}
  \caption{Reference samples and point-level activation maps of six SAE latent directions. Yellow indicates regions that contribute strongly to the activation of the corresponding latent direction.}
  \label{fig:visualization}
\end{figure*}

\begin{figure*}[t]
  \centering
  \begin{subfigure}{0.7\linewidth}
    \includegraphics[width=\linewidth]{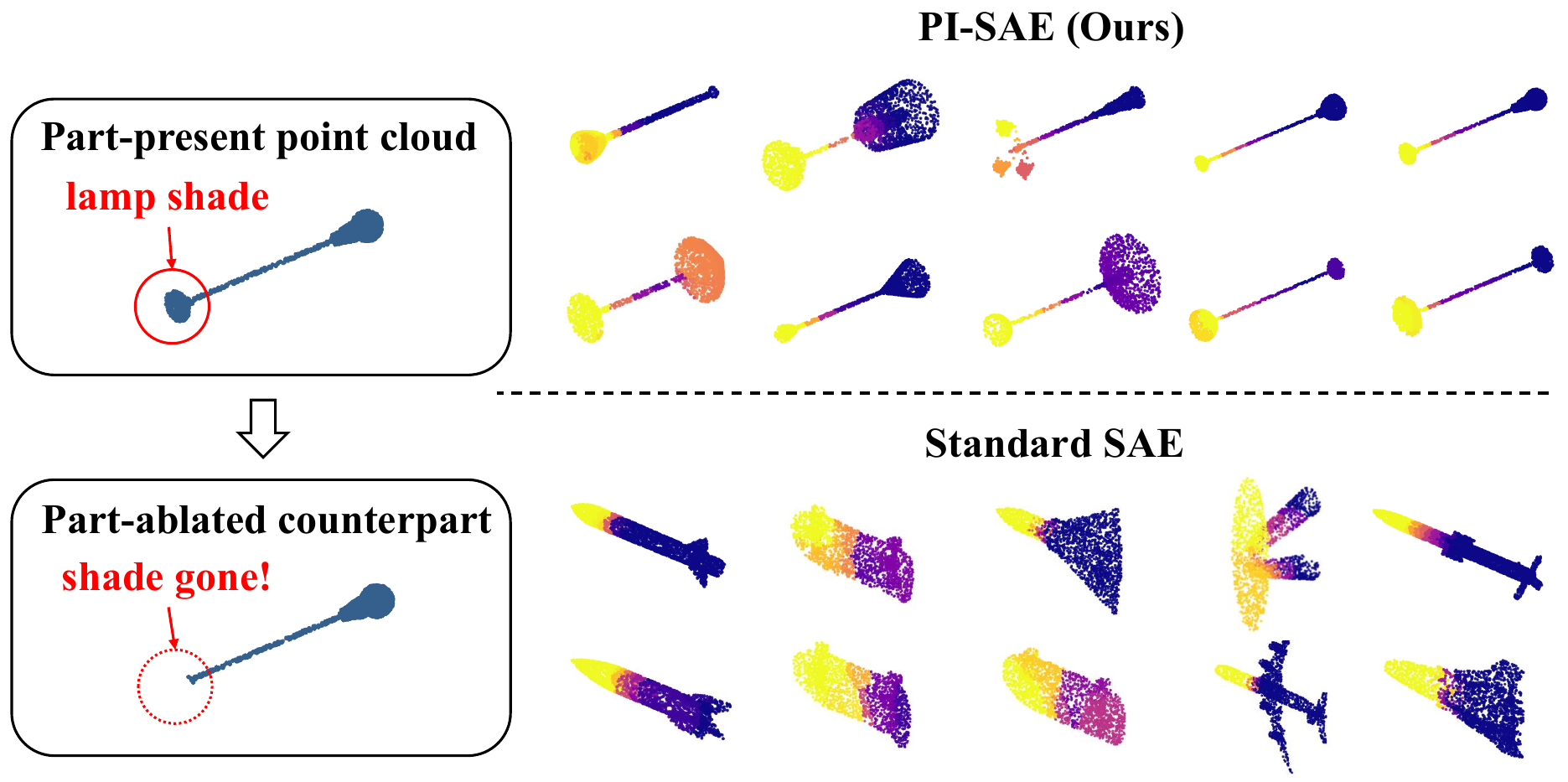}
    \caption{Lamp shade}\label{fig:causal1}
  \end{subfigure}%
  \quad
  \begin{subfigure}{0.7\linewidth}
    \includegraphics[width=\linewidth]{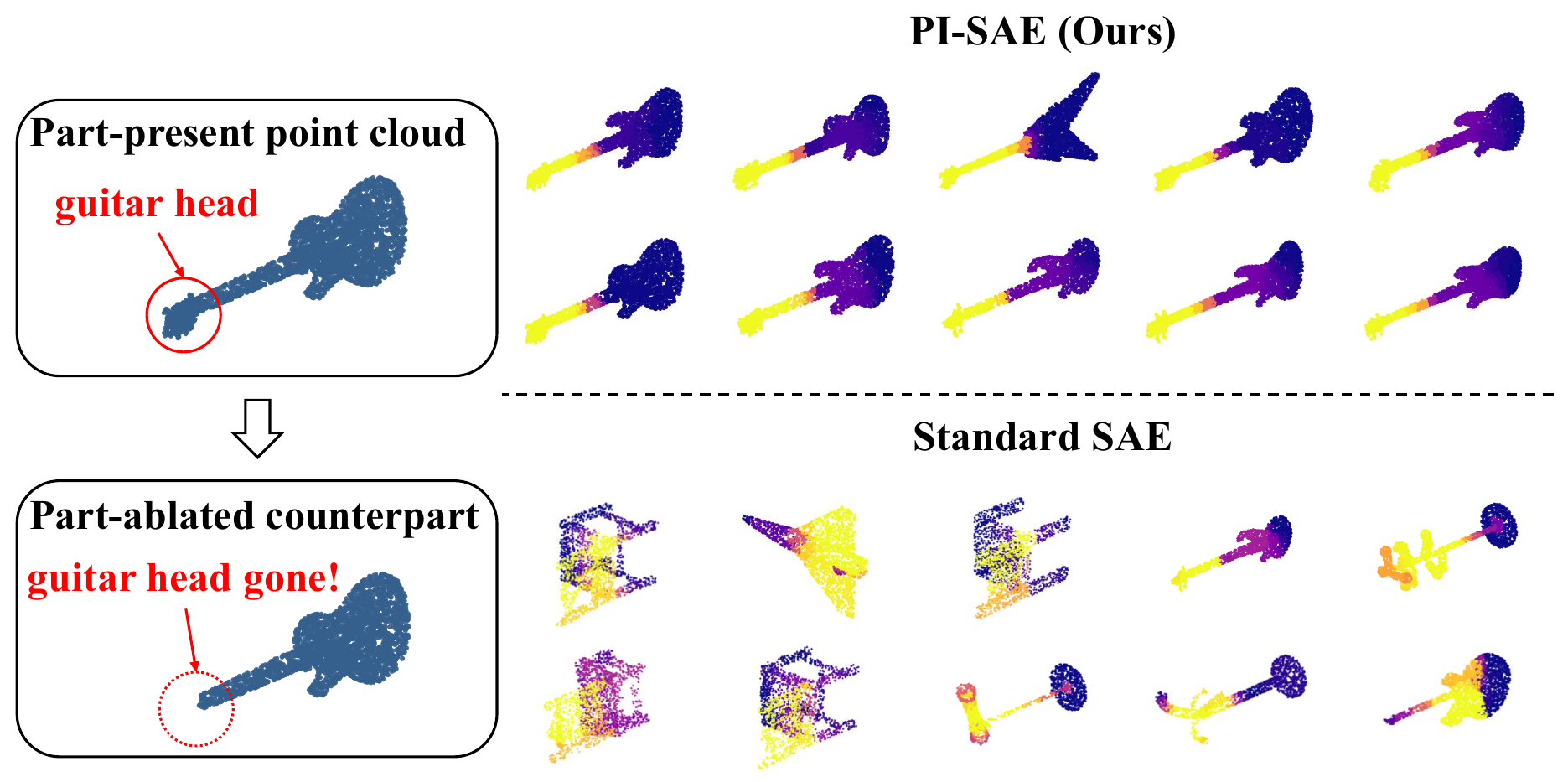}
    \caption{Guitar head}\label{fig:causal2}
  \end{subfigure}
  \caption{Reference samples of the latent directions that exhibit the largest changes after part intervention.}
  \label{fig:causal}
\end{figure*}

In this section, we qualitatively examine whether the SAE latent directions learned by the proposed PI-SAE correspond to human-interpretable concepts. We use Point-Bind as the 3D foundation model in this experiment.

\paragraph{Reference samples with point-level activation map.} 
To facilitate the interpretation of a latent direction, we define point-level activation map that localizes a subset of points that contribute to its sample-level activation. For a given latent direction, we first identify the tokens on which it is activated. Because each token is constructed from a spatially localized subset of the point cloud, we can project each token back to the corresponding points. In Point-Bind~\cite{guo2023point}, for example, the 3D encoder uses $k$-nearest-neighbor grouping to form local point groups, each of which is encoded as a token. By visualizing the reference samples of a latent direction and highlighting the point regions that activate it, we obtain a fine-grained interpretation of the concept represented by that latent direction.

\paragraph{Concept audit.}
Figure~\ref{fig:visualization} shows the reference samples with point-level activation maps for six selected latent directions, where yellow indicates regions that contribute strongly to the activation of the corresponding latent direction. We can see that each latent direction consistently responds to the same semantic part, indicating that it represents the corresponding part concept. From top to bottom, the identified part concepts are \emph{Airplane Wing}, \emph{Lamp Shade}, \emph{Table Leg}, \emph{Chair Back}, \emph{Guitar Head}, and \emph{Knife Blade}. Five of these concepts belong to our target parts in Table~\ref{tab:concepts}, whereas \emph{Knife Blade} is not. These examples show that the proposed PI-SAE not only captures the target part concepts used during training, but also retains the ability to discover additional interpretable concepts beyond the predefined inventory.

We also conduct a concept audit by randomly sampling 100 active latent directions from both the proposed PI-SAE and Standard SAE and manually evaluating whether their reference samples and point-level activation maps correspond to human-interpretable concepts. We find that 88 latent directions from the proposed PI-SAE represent meaningful concepts, compared with 70 from the Standard SAE. This result suggests that the proposed PI-SAE not only aligns a small set of directions with the target part concepts but also learns more human-interpretable concepts.

\paragraph{Causal Evaluation.} 
We further evaluate whether the learned latent directions are causally aligned with the target part concepts. Given a test sample, we remove a target part to generate a part-present sample $\mathbf{X}^{+p}$ and its part-ablated counterpart $\mathbf{X}^{-p}$, and compare their sample-level SAE latent activation vectors. If a latent direction represents the removed part, its activation should exhibit a substantial decrease after the intervention. 

Figure~\ref{fig:causal} illustrates two examples. After removing the lamp shade from a lamp point cloud, the latent direction $m=3487$ from the proposed PI-SAE exhibits the largest activation decrease, reduced from 10.94 to 0, while the remaining latent activations change only slightly. We exanimate the reference samples with point-level activation maps of this latent direction in Figure~\ref{fig:causal1}, which consistently highlight shade regions across different lamps. These observations provide evidences that the latent direction $m=3487$ represents the lamp shade concept. For the Standard SAE, we similarly identify the latent direction with the largest activation change for the same part-intervention pair and visualize its reference samples in Figure~\ref{fig:causal1}. We can see that this direction is unrelated to the removed part and does not correspond to a meaningful concept. Figure~\ref{fig:causal2} presents another example in which the guitar head is removed from a guitar point cloud, demonstrating the same conclusion: PI-SAE identifies a latent direction whose activation is affected by removal of the target part, providing causal evidence that it represents the corresponding part concept.

\subsection{Generalization across 3D Models}
\label{sec:model_generalization}

\begin{figure}[t]
  \centering
  \includegraphics[width=0.9\linewidth]{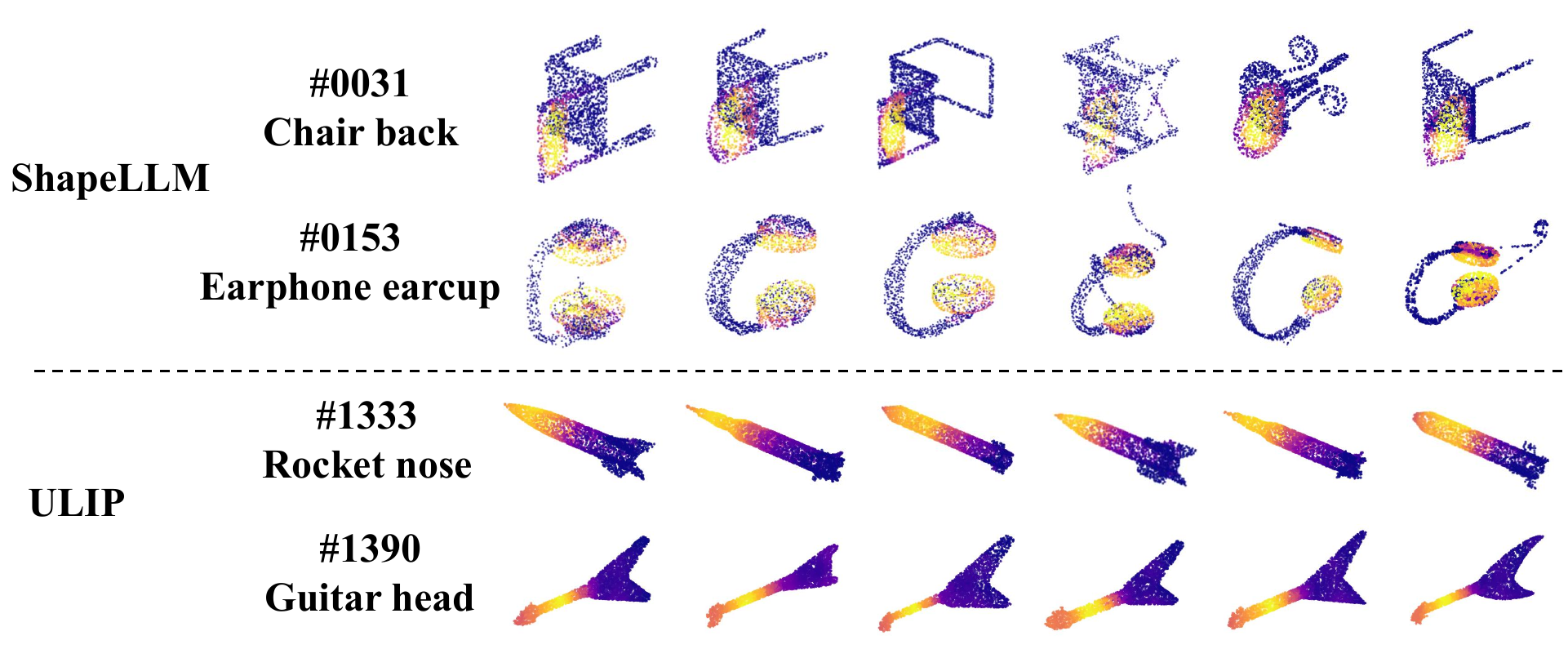}
  \caption{Generalization of PI-SAE to additional 3D models.}
  \label{fig:additional_models}
\end{figure}

To demonstrate the generality of the proposed method, we additionally apply PI-SAE to ULIP~\cite{xue2023ulip} with a PointNeXt backbone~\cite{qian2022pointnext} and ShapeLLM~\cite{qi2024shapellm}. Figure~\ref{fig:additional_models} shows the representative latent directions learned from ULIP and ShapeLLM. For each latent direction, its reference samples and point-level activation maps consistently highlight similar semantic regions across different shapes. These qualitative results suggest that the proposed PI-SAE is not tied to a single 3D architecture. 

\section{SAE Latent as A Concept Bottleneck}
\label{sec:cbm}

\iffalse
\begin{figure}[t]
  \centering
  \includegraphics[width=\linewidth]{Figures/cbm_concept.png}
  \caption{Concept browser used for manual review. \color{red}write a description about this browser and put it into supplemental material}
  \label{fig:cbm_panel}
\end{figure}
\fi

As discussed above, the proposed PI-SAE learns latent directions that represent the target part concepts. In this section, we evaluate whether these SAE-encoded concepts can be used for interpretable point cloud classification. Specifically, we organize the activations of the identified concepts into a SAE-encoded concept layer, analogous to the concept layer of a concept bottleneck model (CBM)~\citep{koh2020concept}. We use Point-Bind as the 3D model for this experiment.

\paragraph{Constructing the SAE-encoded concept layer.}
We consider the 20 target part concepts listed in Table~\ref{tab:concepts} and identify the latent directions associated with each concept. Specifically, we initially identify 772 candidate latent directions with low label entropy and then inspect them using a concept browser that visualizes their reference samples and point-level activation maps. We assign a target concept label to a latent direction only when its reference samples consistently highlight the corresponding semantic part.
Through this process, we find that 17 of the 20 target part concepts are represented by at least one latent direction. These identified concepts cover 13 of the 14 ShapeNetPart classes. \emph{Car} is the only class for which none of the latent directions represent its target concept \emph{Car Wheels}. 

Each of the 17 concepts is associated with one or more latent directions. Given a test point cloud, we compute the activation of each concept as the maximum sample-level activation among all latent directions associated with that concept. The resulting vector of concept activations forms the SAE-encoded concept layer.

\paragraph{Point cloud classification using SAE-encoded concept layer.}
We then perform point cloud classification based on the SAE-encoded concept layer. We consider the 13 classes that are covered by the identified 17 concepts. We evaluate two classification heads: a rule-based classifier and a lightweight MLP classifier. The rule-based classifier predicts the point cloud class associated with the most activated concept. For example, if the concept \emph{lamp shade} activates most strongly, the object class is predicted as \emph{lamp}. The MLP classifier takes the concept-activation vector as input and learns to predict the object class. The MLP classifier has the same architecture for both SAE-encoded concept layer and the Point-Bind embedding-based baseline. 

We compare our SAE-encoded concept layer with a Point-Bind embedding-based baseline. For the baseline, the activation of each concept is defined as the cosine similarity between the frozen Point-Bind embedding of the test point cloud and the text embedding of its corresponding concept prompt, such as \emph{``a chair back''}. This embedding-based concept layer is a conventional approach widely used in image-based concept bottleneck models.

As shown in Table~\ref{tab:cbm_main}, the rule-based classifier using our SAE-encoded concept layer achieves an accuracy of 0.839, comparable to the 0.845 accuracy obtained using Point-Bind embedding-based baseline. For MLP classifier, our SAE-encoded concept layer achieves an accuracy of 0.973, outperforming the 0.951 accuracy obtained with Point-Bind embedding-based baseline. 

These results demonstrate that the SAE-encoded concept layer achieves classification performance comparable to the conventional embedding-based concept layer. Moreover, each concept activation is grounded in identifiable SAE latent directions and can be spatially localized through point-level activation maps, enabling interpretable and geometrically grounded point-cloud classification.

\begin{table}[t]
\centering
\caption{Classification accuracy.}
\begin{tabular*}{\linewidth}{@{\extracolsep{\fill}} l c c c c}
\toprule
Method & Max-concept & MLP \\
\midrule
Embedding-based concept layer & $\mathbf{0.845}$ & $0.951$ \\
SAE-encoded concept layer       & $0.839$ & $\mathbf{0.973}$ \\
\bottomrule
\end{tabular*}

\label{tab:cbm_main}
\end{table}

\section{Conclusion}
In this paper, we propose the Part-Intervention Sparse Autoencoder (PI-SAE), an intervention-based framework for aligning SAE latent directions with a predefined set of shape-part concepts in 3D multimodal foundation models. PI-SAE constructs paired point clouds before and after removing a target part and uses a latent-change concentration loss to encourage the resulting activation change to be captured by a small subset of latent directions. The experimental results show that PI-SAE not only captures the predefined target concepts, but also learns more class-specific latent directions than a conventional reconstruction-only SAE. We further organize the learned directions into an SAE-encoded concept layer and demonstrate its utility for interpretable point-cloud classification. 

\bibliography{main}
\bibliographystyle{tmlr}

\appendix
\section{Appendix}

\subsection{Concept Library Construction and Concept Browser}
\label{sec:supp_browser}

For every SAE latent direction, we rank the ORIG training samples by their
sample-level activation and retrieve the top-$10$ samples as references.
Each reference is displayed together with its point-level activation map,
which shows the spatial regions that activate the latent direction.

To make manual inspection tractable, we retain latent directions whose
top-$10$ references have a dominant-class purity of at least $9/10$. This
produces $772$ class-consistent candidate directions. This filtering step
uses only object-class consistency and does not use the target part labels.

We inspect the candidates using a concept browser. A candidate is assigned to one of the $20$
target concepts when its reference samples belong to the expected object
class and its activation maps consistently highlight the corresponding
semantic part. Candidates that respond consistently to an object class but
do not match a target part concept are labeled as class-related-only.

Among the $772$ reviewed candidates, $159$ latent directions are assigned
to $17$ target concepts, while the remaining $613$ are labeled as
class-related-only. The resulting concept library covers $13$ of the $14$
ShapeNetPart classes. \emph{Car} is the only uncovered class, since no
reliable \emph{Car Wheels} direction is identified in the reviewed candidate
pool.

The browser groups the reviewed directions by their assigned concepts and
displays their latent IDs, dominant classes, reference purity, and top-$10$
reference activation maps. It therefore allows different directions assigned
to the same concept to be compared directly.

\subsection{Construction of the Part-Intervention Dataset}
\label{sec:supp_data}

We construct the part-intervention dataset from the official
ShapeNetPart splits. We retain the $14$ object classes and $20$ target
parts listed in Table~1 of the main paper. Each original point cloud is
used as an anchor, and its part-ablated counterparts are generated using
the ground-truth point-level part annotations. These annotations are
used only to construct the intervention pairs and are not provided to
the SAE or the 3D backbone.

We use two implementations of part intervention, denoted as
\texttt{PART\_DROP} and \texttt{PART\_REMOVE}. Both follow the same
principle described in the main paper: points associated with a selected
target part are removed to construct a part-ablated counterpart.
\texttt{PART\_DROP} is mainly used when the target part forms a clear
semantic region, such as a lamp shade or a guitar head.
\texttt{PART\_REMOVE} is used for parts that may contain several
spatially separated instances, such as chair legs and table legs, so
that the intervention remains localized. In both cases, the original
point cloud and its variant differ primarily in the presence of the
selected part.

We apply the same preprocessing to the original and part-ablated point
clouds. Each point cloud is resampled to $2{,}048$ points, centered at
its centroid, and scaled to fit inside a unit sphere. Only the normalized
XYZ coordinates are passed to the frozen 3D backbone. The original
sample and its variants are grouped using their shared ShapeNetPart
shape ID. A shape can therefore contribute more than one
original--variant pair when its class contains multiple target parts.

The $28{,}165$ training samples reported in the main paper refer to
training records rather than distinct original shapes. As shown in
Table~\ref{tab:supp_data_counts}, this training pool contains
$11{,}604$ original point clouds and $16{,}561$ part-ablated variants.
The Standard SAE is trained only on the original point clouds.
Dataset-only and PI-SAE use the same complete training pool, allowing
their comparison to isolate the effect of the proposed latent-change
concentration loss. All main quantitative SAE results are evaluated on
the same $2{,}746$ original test point clouds. No other augmentation
type is used in the reported experiments.

\begin{table}[t]
  \centering
  \caption{Composition of the training data used by the three SAE
  methods. Drop and Remove denote \texttt{PART\_DROP} and
  \texttt{PART\_REMOVE}, respectively.}
  \label{tab:supp_data_counts}
  \footnotesize
  \setlength{\tabcolsep}{3pt}
  \renewcommand{\arraystretch}{1.05}
  \begin{tabular}{@{}lrrrr@{}}
    \toprule
    Method & ORIG & Drop & Remove & Total \\
    \midrule
    Standard SAE
      & $11{,}604$ & -- & -- & $11{,}604$ \\
    Dataset-only
      & $11{,}604$ & $10{,}019$ & $6{,}542$ & $28{,}165$ \\
    PI-SAE
      & $11{,}604$ & $10{,}019$ & $6{,}542$ & $28{,}165$ \\
    \bottomrule
  \end{tabular}
\end{table}

\end{document}